\documentclass[11pt,letterpaper]{article}
\usepackage[margin=1in]{geometry}
\usepackage{placeins}
\usepackage{times}
\usepackage{amsmath,amssymb,amsthm}
\usepackage[hyphens]{url}
\usepackage{graphicx}
\usepackage{xcolor}
\usepackage{natbib}
\usepackage{caption}
\usepackage{booktabs}
\usepackage{algorithm}
\usepackage{algorithmic}
\usepackage[hidelinks]{hyperref}
\let\cite\citep 
\newtheorem{proposition}{Proposition}

\title{Equal Layer Weights Are Not Enough:\\Layer Specialization in Deep kNN and Input-Adaptive\\Weighting under a Clean-Accuracy Budget}

\usepackage{authblk}
\author[1]{Minh Dung Vu}
\author[1]{Minh Viet Pham}
\author[1, 2]{Thanh Thao Bui}
\author[3]{Manh Toan Nguyen}
\affil[1]{Swinburne University of Technology}
\affil[2]{VinUniversity}
\affil[2]{Swinburne Vietnam, FPT University}
\date{}

\renewcommand{\thesection}{\Roman{section}}

\usepackage{titlesec}
\titleformat{\section}
  {\normalfont\large\bfseries}
  {\thesection.}
  {0.6em}
  {}
\titleformat{\subsection}
  {\normalfont\bfseries}
  {\hspace{1em}\alph{subsection})}
  {0.5em}
  {}

\usepackage{titling}
\pretitle{\begin{center}\LARGE\bfseries}
\posttitle{\end{center}\vskip 0.5em}

\begin{document}
\maketitle

\begin{abstract}
Deep k-Nearest Neighbors (DkNN) augments a neural network with nearest-neighbor evidence from several layers and reports a conformal credibility score, but it weights all layers equally. We argue that equal weighting is unsuitable, because the layers specialize. In a layer-wise analysis on MNIST, SVHN and GTSRB over five seeds, using attacks crafted on the DNN and transferred to DkNN (FGSM, BIM, PGD, AutoAttack, CW), equal-weight DkNN falls to 7--9\% accuracy under DNN-crafted PGD and AutoAttack. Shallow layers retain far more of the signal under these attacks (on MNIST, conv1 alone keeps 69.7\% PGD and 69.2\% AutoAttack accuracy), whereas deeper layers carry most of the clean accuracy, so equal weights dilute the robust signal. Unequal weights can exploit this structure: simple hand-set static weights that up-weight shallow layers raise MNIST PGD accuracy from 8.2\% to 41.8\% for a 0.6-point clean drop. As a further way to use it, we propose \emph{w-interp $(T,b)$}, which interpolates per input between uniform and shallow-layer-oriented weights, using cross-layer neighbor-label agreement as a gate, and preserves the conformal scoring construction. Its gate is calibrated under a clean-accuracy budget enforced on a held-out tune set, so the evaluation drop can deviate slightly from the nominal one point. Paired over seeds, w-interp loses 0.8--1.1 clean points and gains 32, 11 and 5 PGD points and 32, 10 and 5 AutoAttack points on the three datasets, with OOD AUROC changing by at most 0.005. However, w-interp is on par with the hand-set static weights, not better, so the main finding is the layer specialization itself and w-interp is one budgeted, input-adaptive way to exploit it. All attacks are non-adaptive.
\end{abstract}

\section{Introduction}
Safety-critical systems need predictions that come with a trustworthy signal of when to abstain. Deep k-Nearest Neighbors (DkNN)~\cite{papernot2018dknn} offers one: it compares the internal representations of a test input with those of training points at every layer of a network, and converts the agreement among retrieved neighbors into a conformal p-value~\cite{vovk2005conformal}. The result is a prediction together with a credibility score. The original work reported that credibility is low on out-of-distribution and adversarial inputs, and that DkNN is more robust than the underlying network.

Such claims call for re-examination under current evaluation practice~\cite{carlini2019evaluating,tramer2020adaptive}. Re-evaluating DkNN with BIM, PGD and AutoAttack on MNIST, SVHN and GTSRB, we find that accuracy falls below 12\% (Table~\ref{tab:collapse}). Prior work has shown that DkNN can be broken by adaptive attacks~\cite{sitawarin2019dknn}; our result is complementary: even attacks that never look at the neighbor search break equal-weight DkNN. The high accuracy under CW occurs at confidence $\kappa{=}0$, where the attack stops at the decision boundary of the DNN; we do not read it as robustness.

\paragraph{Threat model and terminology.} Throughout, attacks are $\ell_\infty$ or $\ell_2$ attacks \emph{crafted on the DNN and transferred to DkNN}. In particular, ``AutoAttack'' (abbreviated AA in tables) always means \emph{DNN-crafted AutoAttack (standard version) transferred to DkNN}, and the same holds for FGSM, BIM, PGD and CW. These attacks are not adaptive to the nearest-neighbor layers or to any gate. We use them to measure which part of DkNN's behavior survives perturbations that mainly distort deep features, and we make no claim of robustness against an adaptive adversary.

\paragraph{From a failure of equal weighting to layer specialization.} DkNN adds the neighbor votes of all layers with the same weight (Eq.~\ref{eq:dknn}). Our argument has three steps. \emph{First}, equal weighting is unsuitable: it is the configuration that collapses under DNN-crafted PGD and AutoAttack, and it is not a good compromise either, since moving away from it buys large robustness for a small clean-accuracy price. \emph{Second}, the reason is that the layers play different roles. Our layer ablation, which includes AutoAttack, shows that shallow layers keep much more of their predictive signal under attack, while deep layers carry most of the class information that gives DkNN its clean accuracy. No fixed equal weighting is good for both, and equal weights dilute the shallow signal. This is consistent with the observation of \citet{papernot2018dknn} that the neighbors of adversarial inputs are most heterogeneous in shallow layers, a signal that DkNN does not exploit. \emph{Third}, unequal weighting can exploit this structure. A hand-set static weighting that up-weights shallow layers already recovers a large part of the available robustness (Section~\ref{sec:static}).

\paragraph{Adaptive weighting as one way to exploit the structure.} Static weights pay the clean-accuracy price on \emph{all} inputs, although few inputs are adversarial. We therefore also let the weights depend on the input. \emph{w-interp $(T,b)$} estimates how adversarial an input looks from the pattern of neighbor agreement across layers and interpolates between equal weights (clean-looking inputs) and robust weights (suspicious inputs). Interpolating the weights, rather than the p-values, preserves a single conformal nonconformity construction with finite-sample validity up to the $1/(n+1)$ correction in Proposition~\ref{prop:valid}, while calibrating the gate under a clean-accuracy budget turns the robustness–accuracy trade-off into a constrained selection problem. We report honestly that w-interp does not consistently beat the simple static weights (Section~\ref{sec:static}); it is a way to exploit the layer specialization, not the source of it.

\paragraph{Contributions.}
(i) \emph{Equal weighting is unsuitable.} We re-evaluate DkNN under DNN-crafted BIM, PGD and AutoAttack on three datasets over five seeds, and show that equal-weight DkNN collapses to 7--9\% PGD and AutoAttack accuracy even though the attacks are non-adaptive.
(ii) \emph{Layers specialize.} Layer-wise analysis (single-layer and leave-one-out ablations, per-layer p-values, all reported for PGD and AutoAttack) shows that robustness against DNN-crafted attacks is concentrated in shallow layers, that clean accuracy is concentrated in deep layers, and that equal weights dilute the shallow signal.
(iii) \emph{Unequal weighting exploits the specialization.} Hand-set static weights already do so. We additionally propose w-interp $(T,b)$, an input-adaptive layer weighting that stays within the conformal framework (Proposition~\ref{prop:valid}) and is tuned under a clean-accuracy budget. Paired over seeds, it loses 0.8--1.1 clean points and gains 32, 11 and 5 PGD points on MNIST, SVHN and GTSRB, and largely preserves OOD detection. It is on par with hand-set static weights, not better, and we analyze where the remaining gap to a perfect gate comes from.

\paragraph{Code availability.} Code, configuration files and experiment scripts are available at \url{https://github.com/RobinHood6868/winterp-dknn}.

\section{Background and Related Work}
\paragraph{DkNN.} Let a network have layers $\ell=1,\dots,L$. For a test input $x$, let $N_\ell(x)$ be the $k$ training points whose layer-$\ell$ representations are nearest to that of $x$, with labels $y_i$. The nonconformity of label $j$ is
\begin{equation}
\alpha(x,j)=\sum_{\ell=1}^{L}\sum_{i\in N_\ell(x)}\mathbf{1}[y_i\neq j].
\label{eq:dknn}
\end{equation}
With calibration scores $A$, the p-value of label $j$ is $p_j(x)=|\{\alpha'\in A:\alpha'\ge\alpha(x,j)\}|/|A|$. DkNN predicts $\arg\max_j p_j(x)$ and reports $\max_j p_j(x)$ as credibility.

\paragraph{Attacks and evaluation.} We use FGSM~\cite{goodfellow2015fgsm}, BIM~\cite{kurakin2017bim}, PGD~\cite{madry2018pgd}, AutoAttack~\cite{croce2020autoattack} and CW~\cite{carlini2017cw}, all crafted on the DNN and transferred to DkNN. Defenses should be evaluated against attacks adapted to them~\cite{athalye2018obfuscated,tramer2020adaptive,carlini2019evaluating}; we return to this in Section~\ref{sec:limits}.

\paragraph{Attacks on DkNN.} \citet{sitawarin2019dknn} study the robustness of DkNN directly. Because the nearest-neighbor search is not differentiable, they design a gradient-based attack that works with a differentiable approximation of it, and show that an adversary who knows the defense can reduce DkNN's accuracy far below what the transferred attacks reported in the original work suggest. Their attack is \emph{adaptive}, ours are not, and the two evaluations answer different questions: theirs asks whether DkNN is secure against an adversary that targets the neighbor search; ours asks which layers keep their predictive signal under perturbations optimized for the DNN. The first is the reason we make no adaptive-robustness claim, and an adaptive attack on layer-weighted DkNN would also have to target the gate (Section~\ref{sec:limits}). We did not run their attack against w-interp, and doing so is the most important missing experiment.

\paragraph{Other nearest-neighbor defenses.} \citet{wang2018nn_robust} analyze the robustness of nearest-neighbor classifiers, \citet{dubey2019webscale} defend with web-scale nearest-neighbor search, and \citet{cohen2020influence} detect adversarial inputs with influence functions and nearest neighbors. \citet{lee2018mahalanobis} combine per-layer Mahalanobis scores with learned weights for detection, which is conceptually close to our learned layer weights; we instead keep the conformal DkNN output and weight the layers inside the nonconformity measure.

\paragraph{Gating and mixtures of experts.} Input-dependent mixing has a long history in mixtures of experts (MoE), where a gating network softly assigns each input to experts~\cite{jacobs1991moe}, and sparse gating scales this to very large models~\cite{shazeer2017outrageously}; recent work also studies the adversarial robustness of MoE models~\cite{puigcerver2022adversarial}. Our gate shares the idea of routing each input according to its own features, but differs in three ways. First, the ``experts'' are not trained networks but two fixed weightings (equal and robust) of one nearest-neighbor vote. Second, the gate is a low-dimensional logistic score on neighbor-agreement features, fit on a small tune set with a clean-accuracy budget, not trained end-to-end with the experts. Third, the mixing happens on the layer weights inside a single nonconformity measure, rather than on separately calibrated outputs, which preserves the conformal score construction used in Proposition~\ref{prop:valid}. Our weight-network variant (w-net) is the closest analog of a learned MoE gate in this paper.

\section{Layer Specialization: Why Equal Weighting Is Not Enough}
\label{sec:layers}
\subsection{Equal-weight DkNN under stronger attacks}
Table~\ref{tab:collapse} compares the DNN with equal-weight DkNN. DNN-crafted PGD and AutoAttack reduce the DNN to near zero accuracy, and DkNN retains only 7--9\%. BIM gives nearly identical numbers to PGD and is omitted here (MNIST 8.0, SVHN 8.6, GTSRB 11.9). FGSM, a single-step attack, leaves DkNN at 42.0\%, 17.9\% and 22.3\%, which is the regime in which robustness was originally reported. CW at $\kappa{=}0$ yields 75--90\%, consistent with minimum-norm perturbations that only just cross the DNN boundary; we treat this as a weak-attack artifact, not evidence of robustness.

\begin{table}[t]
\centering
\small
\setlength{\tabcolsep}{2.5pt}
\begin{tabular}{llccccc}
\toprule
Data & Model & Clean & FGSM & PGD & AA & CW \\
\midrule
MNIST & DNN  & 99.0 & 18.4 & 0.1 & 0.0 & 0.0 \\
      & DkNN & 98.8 & 42.0 & 8.2 & 7.0 & 90.0 \\
\addlinespace[3pt]
SVHN  & DNN  & 88.9 & 6.1  & 0.4 & 0.1 & 0.0 \\
      & DkNN & 89.4 & 17.9 & 8.3 & 8.9 & 77.7 \\
\addlinespace[3pt]
GTSRB & DNN  & 90.7 & 11.7 & 3.5 & 0.0 & 0.0 \\
      & DkNN & 90.1 & 22.3 & 8.3 & 7.5 & 75.2 \\
\bottomrule
\end{tabular}
\caption{Accuracy (\%) under DNN-crafted attacks transferred to DkNN, on 1{,}000 test images, mean of 5 seeds (std $\le 3.4$); clean accuracy is on the same images. AA: DNN-crafted AutoAttack transferred to DkNN. DkNN uses equal layer weights.}
\label{tab:collapse}
\end{table}

\subsection{Layers specialize: ablation}
\begin{figure*}[t]
\centering
\includegraphics[width=0.95\textwidth]{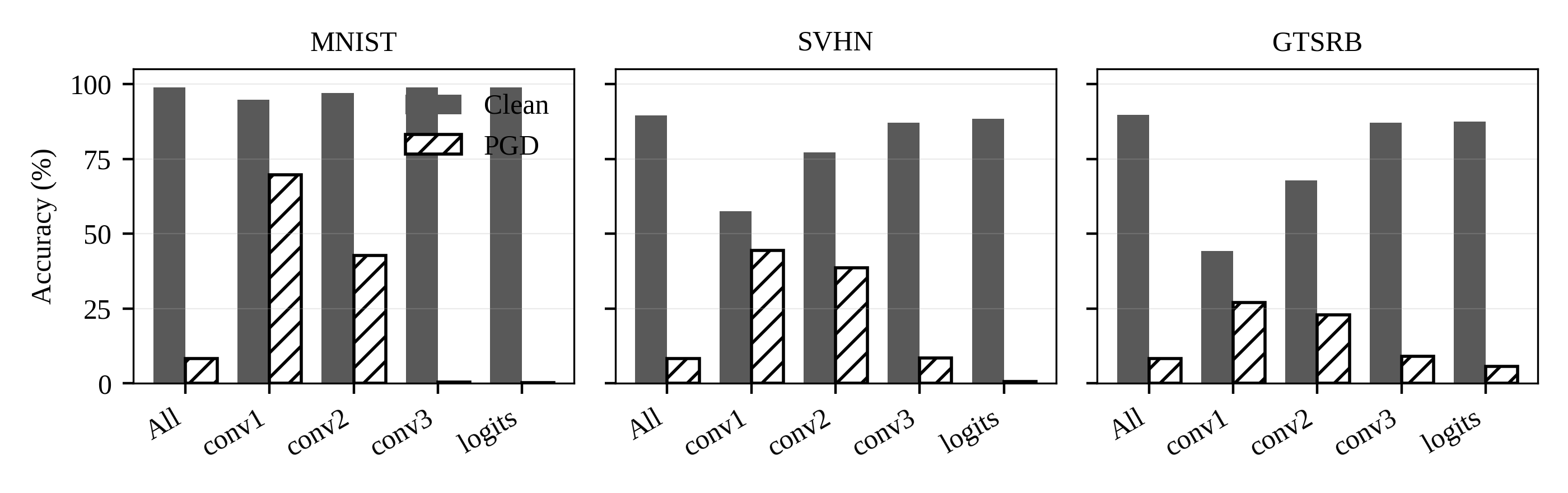}
\caption{Layer ablation: clean, PGD and AutoAttack accuracy (\%) when DkNN uses all layers with equal weights or a single layer. Attacks are DNN-crafted and transferred to DkNN. Mean of 5 seeds; error bars show std over seeds.}
\label{fig:ablation}
\end{figure*}

We compute DkNN using a single layer (``only'') or all layers but one (``drop''). Figure~\ref{fig:ablation} and Table~\ref{tab:ablation} (Appendix~\ref{app:ablation}) show a consistent pattern, for both PGD and AutoAttack. On MNIST, conv1 alone keeps 69.7\% PGD and 69.2\% AutoAttack accuracy at 94.7\% clean accuracy, while conv3 and the logits are almost fully broken (PGD 0.4\% and 0.2\%, AutoAttack 0.6\% and 0.3\%) yet have the best clean accuracy (98.9\% and 98.8\%). The layers therefore specialize, and equal weights \emph{dilute} the shallow signal: all four layers together reach 8.2\% PGD and 7.0\% AutoAttack accuracy, far below conv1 alone. Removing only the deepest layer already helps: dropping the logits raises MNIST PGD and AutoAttack accuracy to 34.1\% and 32.0\% at 98.5\% clean accuracy, while dropping conv1 or conv2 lowers them to 0.7\% and 0.6\% (conv1) or 0.7\% and 0.5\% (conv2). The same ordering holds on SVHN and GTSRB, but the price of shallow layers is much higher there: conv1 alone reaches only 57.5\% and 44.2\% clean accuracy, for AutoAttack accuracy of 44.3\% and 24.6\% (against 8.9\% and 7.5\% for equal weights). Robustness is therefore concentrated in shallow layers, and so is a loss of class information on the harder datasets. PGD and AutoAttack accuracies differ by at most 2.4 points in every row of Table~\ref{tab:ablation}, so the conclusions do not depend on which of the two attacks is used.

This is the central trade-off of the paper. A weighting that trusts shallow layers is robust but inaccurate; one that trusts deep layers is accurate but not robust; and equal weights, which give every layer the same say, are neither. Layers should therefore not be weighted equally, and a weighting that is allowed to depend on the input could use shallow-layer weights only where they are needed.

A caution on interpretation: the attacks are crafted against the DNN's output, so they perturb deep features strongly and shallow features little. Shallow-layer robustness may partly reflect this non-adaptivity rather than an intrinsic property (Section~\ref{sec:limits}).

\subsection{Unequal static weights exploit the specialization}
\label{sec:static}
With layers ordered from shallow to deep and unnormalized weights, case1 uses $w=(3,1,\dots,1)$ and case2 uses $w=(3,2,1,\dots,1)$; these heuristic values were not tuned on any data, but the decision to up-weight shallow layers is of course motivated by the ablation above. Hand-set weights move DkNN along the trade-off (Table~\ref{tab:main}). On MNIST, case1 raises PGD accuracy from 8.2\% to 41.8\% (AutoAttack from 7.0\% to 40.1\%) for a 0.6-point paired clean drop. On SVHN, case2 raises PGD accuracy from 8.3\% to 20.3\% (AutoAttack 8.9\% to 19.8\%) for a 1.8-point drop; on GTSRB, from 8.3\% to 13.3\% (AutoAttack 7.5\% to 12.6\%) for a 1.7-point drop. Equal weights are thus not the best operating point on any of the three datasets: a small change of the weights buys a large part of the available robustness. These weights are simple and effective. They are, however, fixed, chosen by hand, and applied to every input.

A natural alternative is to keep the layers separate: calibrate each layer on its own and combine the $L$ p-values by their mean, their minimum, or Fisher's method (a heuristic, not a valid p-value). This does not exploit the layer structure. On MNIST the three combinations leave PGD accuracy at 8.1\%, 5.0\% and 6.4\% (AutoAttack 5.8\%, 4.9\%, 4.8\%), against 8.2\% (7.0\%) for equal weights. On SVHN and GTSRB the best gain in PGD accuracy is 5.5 and 5.1 points (mean combination; AutoAttack 4.3 and 4.7), which costs 3.5 and 4.3 clean points; Fisher's method costs under 1.2 clean points but gains 4.2 and 0.1 PGD points. Weighting the layers inside a single nonconformity measure is the better trade (case2 gains 12.0 and 5.0 PGD points for 1.8 and 1.7 clean points).

\section{Methodology}
\label{sec:method}
This section describes one way of exploiting the layer specialization above beyond fixed weights: an input-adaptive weighting. Its purpose is to avoid paying the clean-accuracy price of shallow-layer weights on inputs that do not need them.

\subsection{Weighted DkNN}
We replace Eq.~(\ref{eq:dknn}) by a weighted sum,
\begin{equation}
\alpha_w(x,j)=\sum_{\ell=1}^{L} w_\ell\sum_{i\in N_\ell(x)}\mathbf{1}[y_i\neq j],
\end{equation}
with weights $w_\ell\ge 0$, and recompute the calibration scores with the same weights. The calibration set is a subset of held-out test images that is disjoint from the tune and evaluation sets (Section~\ref{sec:setup}). Since $w$ is fit on the tune set only, calibration and evaluation inputs remain exchangeable given $w$, and the p-values of evaluation inputs are computed against images used neither for fitting nor for reporting. Equal weights recover DkNN, and p-values are invariant to a common rescaling of $w$.

\subsection{Robust anchor weights}
Let $c_\ell(x,j)$ be the number of layer-$\ell$ neighbors with label $j$, so that $\sum_{i\in N_\ell(x)}\mathbf{1}[y_i\neq j]=k-c_\ell(x,j)$. We obtain a robust weight vector $w^{\mathrm{adv}}$ by softmax regression on the neighbor counts of the true class, with logits $z_j(x;w)=\sum_\ell w_\ell\,c_\ell(x,j)/k$ and $w_\ell=\mathrm{softplus}(r_\ell)\ge 0$, minimizing
\begin{equation}
\mathcal{L}(w)=\mathrm{CE}_{\mathrm{clean}}(w)+\lambda\,\mathrm{CE}_{\mathrm{FGSM}}(w),
\end{equation}
then rescaling $w$ to mean one. The counts $c_\ell$ are precomputed constants, so no gradient passes through the nearest-neighbor search. We reserve 1{,}500 images from the original test split as a \emph{tune set} and use them, together with their FGSM counterparts, to fit $w$ (Adam, 500 steps, learning rate 0.05). These tuning images are disjoint from the calibration and evaluation sets and are never used for reporting test performance.

Here $\lambda=0$ gives clean-only weights and $\lambda\to\infty$ FGSM-only weights, and sweeping $\lambda$ traces a Pareto frontier between clean and robust accuracy (Table~\ref{tab:sweep}, Appendix~\ref{app:sweep}). The sweep serves two purposes: it provides the anchor $w^{\mathrm{adv}}$ for our method (the clean+FGSM vector, $\lambda{=}1$, in the main experiments; the FGSM-only vector is studied as an alternative), and it is the main learned static baseline. For the static baseline, $\lambda^\ast$ is, for each seed, the value in $\{0.03,0.1,0.3,1,3,10\}$ with the highest FGSM accuracy on the tune set among those whose tune clean accuracy is at most one point below that of equal weights; if no value satisfies the constraint we take $\lambda=0.03$. Because $\lambda^\ast$ varies across seeds, Table~\ref{tab:main} and Figure~\ref{fig:pareto} use fixed values from the sweep ($0.1$ for MNIST and SVHN, $0.3$ for GTSRB); these were picked after seeing the results and are mildly optimistic for the static baseline.

\subsection{The gate}
With $p_\ell(x)=c_\ell(x,\cdot)/k$, we compute for every layer the maximum and the entropy of $p_\ell$, and for every pair of layers the overlap $\langle p_\ell,p_m\rangle$. These features describe how consistently the layers agree on a label, which is the quantity that differs between clean and adversarial inputs. A logistic regression on the standardized features, trained on the tune set (clean versus FGSM), gives a score $s(x)$. A plain gate is $g(x)=\sigma(s(x))$. We use the calibrated gate
\begin{equation}
g_{T,b}(x)=\sigma\!\big((s(x)-b)/T\big),
\end{equation}
where the offset $b$ sets \emph{how suspicious an input must be} before robust weights are used, and the temperature $T$ sets how sharply the weights switch. Raising $b$ keeps clean inputs at equal weights, which is what protects clean accuracy.

\subsection{Weight interpolation}
Given the gate value $g=g_{T,b}(x)$, which is also the interpolation coefficient, w-interp mixes the weights \emph{before} voting,
\begin{equation}
w(x)=(1-g)\,w^{\mathrm{eq}}+g\,w^{\mathrm{adv}},
\end{equation}
\begin{equation}
\alpha(x,j)=\sum_{\ell} w_\ell(x)\,\big(k-c_\ell(x,j)\big),
\end{equation}
and every calibration point $x_i$ uses its own weights $w(x_i)$. All labels $j$ of an input share the same $w(x)$, so the predicted label is the winner of the weighted vote under $w(x)$; the calibration set affects only credibility and AUROC, not accuracy. Algorithm~\ref{alg:wdknn} summarizes inference.

\begin{algorithm}[tb]
\caption{w-interp $(T,b)$ Inference}
\label{alg:wdknn}
\textbf{Input}: test input $x$; training representations per layer; calibration scores $A$ (each computed with its own $w(x_i)$)\\
\textbf{Parameter}: neighbors $k$; anchors $w^{\mathrm{eq}},w^{\mathrm{adv}}$; gate $s(\cdot)$; $T,b$
\begin{algorithmic}[1]
\FOR{each layer $\ell=1,\dots,L$}
\STATE $N_\ell(x) \leftarrow$ $k$ nearest training representations of $x$
\STATE $c_\ell(x,\cdot) \leftarrow$ label counts in $N_\ell(x)$
\ENDFOR
\STATE $g \leftarrow \sigma\big((s(x)-b)/T\big)$, where $s$ uses $\{c_\ell(x,\cdot)\}_\ell$
\STATE $w(x) \leftarrow (1-g)\,w^{\mathrm{eq}}+g\,w^{\mathrm{adv}}$
\FOR{each label $j$}
\STATE $\alpha(x,j) \leftarrow \sum_{\ell} w_\ell(x)\,(k-c_\ell(x,j))$
\STATE $p_j(x) \leftarrow |\{\alpha'\in A:\alpha'\ge\alpha(x,j)\}|/|A|$
\ENDFOR
\STATE \textbf{return} $\hat y=\arg\max_j p_j(x)$, credibility $\max_j p_j(x)$
\end{algorithmic}
\end{algorithm}

\begin{proposition}[Validity for clean inputs]
\label{prop:valid}
Fix the training index, the anchors, the gate and $(T,b)$ using the tune set only. Let $A=\{\alpha(x_i,y_i)\}_{i=1}^{n}$ be the scores of the calibration set, and let $(x,y)$ be a test pair such that $(x_1,y_1),\dots,(x_n,y_n),(x,y)$ are exchangeable. Then for every $t\in[0,1]$, $\Pr[p_y(x)\le t]\le t+1/(n+1)$.
\end{proposition}
\noindent\emph{Proof sketch.} With the tune set fixed, $\alpha(\cdot,\cdot)$ is a deterministic function of $(x,j)$ that is applied identically to calibration and test pairs, since $w(x)$ depends only on $x$. The scores $\alpha(x_i,y_i)$ and $\alpha(x,y)$ are therefore exchangeable, and the standard split-conformal argument gives $\Pr[(1+|\{i:\alpha_i\ge\alpha(x,y)\}|)/(n+1)\le u]\le u$. The p-value used here omits the $+1$ terms, so $p_y(x)\le t$ implies that the corrected value is at most $(1+nt)/(n+1)\le t+1/(n+1)$.

The proposition concerns credibility on exchangeable clean inputs. It gives no guarantee under attack or distribution shift. It also holds for any fixed static weighting (take $g$ constant), so validity separates w-interp from p-value mixing, not from static weights. Mixing the \emph{p-values} of two separately calibrated DkNNs does not satisfy it (we test this as a baseline below).

\paragraph{Scale.} Both anchors have mean one, so $w(x)$ has mean one for every $x$ and nonconformity scores of different inputs stay on a comparable scale.

\subsection{Budgeted selection of \texorpdfstring{$(T,b)$}{(T,b)}}
All hyperparameters use the tune set only. We search $T\in\{1,0.5,0.25,0.1,0.05\}$ and $b\in\{0\}\cup\{$the $0.5,0.75,0.9,0.95,0.98$ quantiles of the clean tune scores$\}$ using out-of-fold scores (two folds, split by image so that a clean image and its FGSM version share a fold). We choose the setting with the highest FGSM accuracy among those whose clean accuracy is at most one point below equal weights. The budget makes the clean--robust trade-off explicit: we ask for the most robustness available for at most one point of clean accuracy, and report what this buys.

\paragraph{What the budget does and does not guarantee.} The one-point budget is a constraint on the \emph{tune set}: it compares out-of-fold clean accuracy of a candidate $(T,b)$ with that of equal weights on the same 1{,}500 tune images. It is not a guarantee on the evaluation set, for three reasons: (i) the final gate and anchors are refit on the whole tune set, whereas selection used out-of-fold scores; (ii) the evaluation images are different, and on 1{,}500 images one point is only 15 images, comparable to the sampling error of a paired accuracy difference; (iii) the constraint is applied per seed, whereas we report means over seeds. The evaluation-set clean drop can therefore be slightly larger or smaller than one point; in our runs it is $0.8\pm0.2$, $1.0\pm0.3$ and $1.1\pm0.4$ points (Table~\ref{tab:paired}), so the GTSRB mean exceeds the nominal budget by 0.1 point, within one standard deviation over seeds. We read the budget as a control knob that keeps the clean drop \emph{around} one point, not as a hard bound.

\subsection{Comparison methods}
\paragraph{Gated (p-value mixing).} The p-values of the two anchors, each calibrated separately, are mixed: $p(x)=(1-g)\,p^{\mathrm{eq}}(x)+g\,p^{\mathrm{adv}}(x)$, using the same gate and $(T,b)$ selection. This is a heuristic score, not a valid conformal p-value.

\paragraph{Weight network (w-net).} A network outputs one weight per layer, $w(x)=L\cdot\mathrm{softmax}(f_\theta(\phi(x)))$, where $\phi(x)$ are the gate features and $f_\theta$ has one hidden layer of 32 ReLU units, initialized so that $w(x)=w^{\mathrm{eq}}$. It minimizes the cross-entropy of $s\sum_\ell w_\ell(x)c_\ell(x,\cdot)/k$ with a learned scale $s>0$, on FGSM images (or clean+FGSM images), plus $\lambda_{\mathrm{clean}}\|w(x)-w^{\mathrm{eq}}\|^2$ on clean images and $10^{-3}\,\mathrm{mean}_\ell(w_\ell-1)^2$. We train with Adam (learning rate $10^{-2}$, weight decay $10^{-3}$, at most 600 steps, early stopping on the validation split) and retrain on the whole tune set with the $\lambda_{\mathrm{clean}}\in\{0.1,1,10\}$ selected on a 30\% validation split under the same one-point budget.

\paragraph{Oracle gate.} A gate that knows whether $x$ is adversarial is reported only as an upper bound on what a perfect gate could achieve.

\subsection{Evaluation protocol}
We treat the problem as two objectives. A method is useful if it raises robust accuracy while losing little clean accuracy relative to equal-weight DkNN (or the DNN). We therefore report clean, PGD and AutoAttack accuracy jointly, plot all methods on the clean--PGD plane, report differences to equal weights paired per seed, and compare adaptive methods with the static frontier and with the hand-set weights at matched clean accuracy.

\section{Experiments}
\label{sec:setup}
\subsection{Setup}
\paragraph{Data and models.} MNIST, SVHN and GTSRB~\cite{lecun1998mnist,netzer2011svhn,stallkamp2012gtsrb}, each with the small CNN of \citet{papernot2018dknn}: convolutions with 64 ($8{\times}8$, stride 2), 128 ($6{\times}6$, stride 2) and 128 ($5{\times}5$) filters, a 200-unit fully connected layer (GTSRB only) and a linear output layer, trained with Adam (learning rate $10^{-3}$, batch 128) for 10, 15 and 25 epochs. DkNN uses the post-ReLU convolutional activations (and fc200 for GTSRB) and the logits, so $L=4$ layers (MNIST, SVHN) or $L=5$ (GTSRB). Neighbors ($k{=}75$) are retrieved in Hamming distance on 256-bit random-hyperplane codes of mean-centered activations. Out-of-distribution sets are notMNIST~\cite{bulatov2011notmnist} and 45$^\circ$-rotated MNIST for MNIST, and CIFAR-10~\cite{krizhevsky2009cifar} and 45$^\circ$-rotated SVHN for SVHN. All results are mean $\pm$ std over seeds 0--4.

\paragraph{Data splits.} The network and the nearest-neighbor index use only the original training split. For each seed, we randomly partition the original test split into three disjoint subsets: a \emph{calibration set} (750 images for MNIST and SVHN, 850 for GTSRB), a \emph{tune set} (1{,}500 images), and an \emph{evaluation set} (all remaining images). The calibration set is used only to compute the calibration scores $A$. The tune set is used only to fit the layer weights, gates and weight networks and to select their hyperparameters (including the out-of-fold and validation splits, which lie entirely within the tune set). All reported numbers use only the evaluation set. Clean accuracy in Table~\ref{tab:main} is computed on the full evaluation set; attacked accuracies (and the clean accuracy in Table~\ref{tab:collapse}) are computed on a random subset of 1{,}000 evaluation images per seed; in-distribution inputs for OOD AUROC are at most 10{,}000 evaluation images, and the rotated OOD sets are built from evaluation images only. No image appears in more than one subset.

\paragraph{Attacks.} All attacks are crafted on the DNN and transferred to DkNN. $\ell_\infty$ attacks with $\epsilon{=}0.25$ (MNIST), $0.05$ (SVHN) and $0.1$ (GTSRB): FGSM; BIM (100 iterations, $\alpha{=}0.01$ on MNIST; 20 iterations, $\alpha{=}0.005$ on SVHN and GTSRB); PGD (50 iterations, $\alpha{=}0.0125$, $0.0025$, $0.005$); AutoAttack (standard); and CW-$\ell_2$ with $\kappa{=}0$, initial constant $10^{-4}$ (6 binary-search steps) and 2000 iterations. PGD uses a random start and step size $2.5\epsilon/50$. All attacks are computed with full white-box access to the DNN and transferred to DkNN; they are \emph{not} adaptive to the nearest-neighbor layers or to the gate. Each attack is applied to a random subset of 1{,}000 evaluation images per dataset and seed. Only FGSM is seen when fitting weights and gates; BIM, PGD, AutoAttack and CW are unseen.

\paragraph{Metrics.} Clean and adversarial accuracy; AUROC for OOD detection using credibility (and softmax confidence for the DNN) as the score; mean credibility of the adversarial inputs that DkNN misclassifies (CredWrong); and ECE of credibility, as a descriptive statistic.

\paragraph{Reproducibility.} All splits, seeds, architectures, attack parameters and selection grids are given above. Code and configuration files are available at \url{https://github.com/RobinHood6868/winterp-dknn}.

\begin{table*}[t]
\centering
\footnotesize
\setlength{\tabcolsep}{2.5pt}
\resizebox{\textwidth}{!}{%
\begin{tabular}{lccccccccc}
\toprule
 & \multicolumn{3}{c}{MNIST} & \multicolumn{3}{c}{SVHN} & \multicolumn{3}{c}{GTSRB} \\
\cmidrule(lr){2-4}\cmidrule(lr){5-7}\cmidrule(lr){8-10}
Method & Clean & PGD & AA & Clean & PGD & AA & Clean & PGD & AA \\
\midrule
Equal (DkNN)                    & 98.8 & 8.2 $\pm$ 2.9  & 7.0 $\pm$ 3.4  & 89.5 & 8.3 $\pm$ 2.4  & 8.9 $\pm$ 1.7  & 89.8 & 8.3 $\pm$ 1.2  & 7.5 $\pm$ 1.7 \\
Hand-set case1                  & 98.3 & 41.8 $\pm$ 1.2 & 40.1 $\pm$ 0.5 & 88.2 & 16.4 $\pm$ 2.7 & 16.4 $\pm$ 1.8 & 88.7 & 11.4 $\pm$ 1.3 & 10.8 $\pm$ 2.4 \\
Hand-set case2                  & 98.2 & 41.6 $\pm$ 0.6 & 39.6 $\pm$ 0.8 & 87.7 & 20.3 $\pm$ 2.8 & 19.8 $\pm$ 2.1 & 88.1 & 13.3 $\pm$ 1.5 & 12.6 $\pm$ 2.5 \\
Learned (FGSM only)             & 95.1 & 68.8 $\pm$ 1.4 & 68.3 $\pm$ 1.6 & 73.0 & 45.5 $\pm$ 2.6 & 44.0 $\pm$ 2.1 & 58.9 & 27.5 $\pm$ 0.8 & 25.5 $\pm$ 1.6 \\
Learned static, fixed $\lambda$ & 97.9 & 48.4 $\pm$ 2.9 & 47.2 $\pm$ 3.1 & 89.2 & 11.0 $\pm$ 2.3 & 11.7 $\pm$ 1.7 & 89.1 & 10.7 $\pm$ 1.7 & 9.8 $\pm$ 1.9 \\
Gated $(T,b)$                   & 97.9 & 43.0 $\pm$ 2.4 & 41.8 $\pm$ 2.8 & 88.6 & 20.0 $\pm$ 2.8 & 19.8 $\pm$ 2.4 & 88.9 & 12.3 $\pm$ 1.5 & 11.9 $\pm$ 2.3 \\
w-net                           & 98.0 & 43.7 $\pm$ 6.5 & 41.8 $\pm$ 7.0 & 89.0 & 16.9 $\pm$ 3.7 & 17.0 $\pm$ 3.0 & 88.9 & 14.0 $\pm$ 1.7 & 14.2 $\pm$ 0.7 \\
\textbf{w-interp $(T,b)$}       & \textbf{98.1} & \textbf{40.5 $\pm$ 4.3} & \textbf{39.0 $\pm$ 3.8} & \textbf{88.4} & \textbf{19.7 $\pm$ 2.5} & \textbf{19.2 $\pm$ 2.0} & \textbf{88.7} & \textbf{13.2 $\pm$ 1.4} & \textbf{12.8 $\pm$ 1.9} \\
\midrule
Oracle (upper bound) & 98.8 & 68.8 $\pm$ 1.4 & 68.3 $\pm$ 1.6 & 89.5 & 45.5 $\pm$ 2.6 & 44.0 $\pm$ 2.1 & 89.8 & 27.5 $\pm$ 0.8 & 25.5 $\pm$ 1.6 \\
\bottomrule
\end{tabular}}
\caption{Clean, PGD and AA accuracy (\%) under DNN-crafted attacks transferred to DkNN, mean of 5 seeds; std of clean accuracy $\le 0.9$. AA: DNN-crafted AutoAttack (standard) transferred to DkNN. Static: $\lambda{=}0.1$ (MNIST, SVHN) and $0.3$ (GTSRB), same for all 5 seeds. Adaptive variants use the equal $\rightarrow$ clean+FGSM anchors. The oracle knows which inputs are adversarial and is not a method. Clean: full evaluation set; PGD and AA: the 1{,}000 attacked images.}
\label{tab:main}
\end{table*}

\subsection{Main results}
\begin{figure*}[t]
\centering
\includegraphics[width=0.95\textwidth]{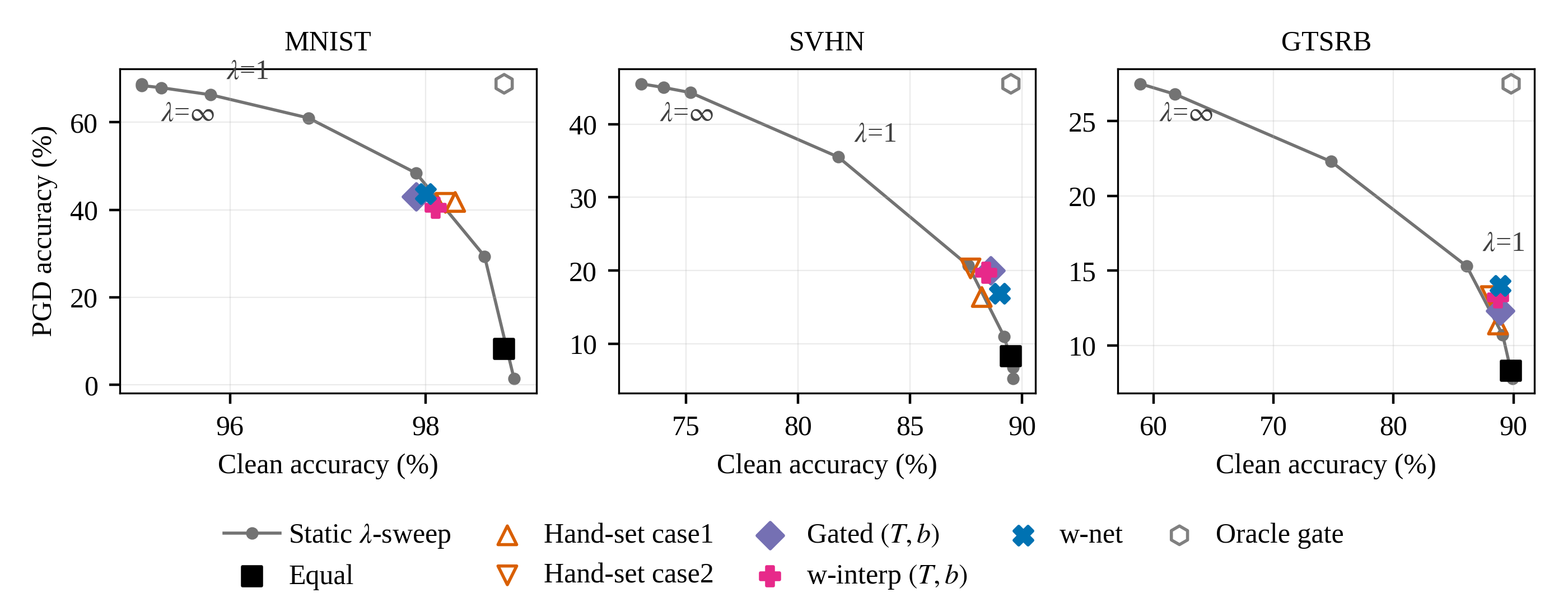}
\caption{Clean versus PGD accuracy (\%) under DNN-crafted PGD transferred to DkNN. The line is the static $\lambda$-sweep ($\lambda{=}0$ at the lower right, $\lambda{=}\infty$ at the upper left); markers show equal, hand-set and adaptive weights. The oracle gate is an upper bound, not a method.}
\label{fig:pareto}
\end{figure*}

Table~\ref{tab:main} summarizes the main comparison for clean, PGD and AutoAttack accuracy, and Figure~\ref{fig:pareto} shows the clean--PGD plane. Increasing $\lambda$ moves static weights smoothly from equal weights toward FGSM-only weights. On MNIST, the sweep goes from 98.9\% clean and 1.5\% PGD accuracy ($\lambda{=}0$) to 95.1\% and 68.8\% ($\lambda{=}\infty$), and static weights at $\lambda{=}0.1$ already reach 97.9\% and 48.4\%. The frontier is much steeper on SVHN and GTSRB, where FGSM-only weights cost 16.5 and 31 clean points (Table~\ref{tab:sweep}).

\paragraph{Cost and gain relative to equal weights.} Table~\ref{tab:paired} reports differences to equal weights, paired per seed. w-interp $(T,b)$ loses $0.8\pm0.2$ (MNIST), $1.0\pm0.3$ (SVHN) and $1.1\pm0.4$ (GTSRB) clean points, and gains $32.3\pm6.1$, $11.3\pm1.7$ and $4.9\pm1.3$ PGD points and $31.9\pm6.2$, $10.3\pm1.1$ and $5.2\pm0.8$ AutoAttack points. BIM gives the same picture (31.3, 10.6, 3.9). The gain is largest where shallow layers are cheap in clean accuracy (MNIST) and smallest where they are expensive (GTSRB), as predicted by the ablation. Since only FGSM is seen when fitting, the gains on BIM, PGD and AutoAttack show that the weights transfer to stronger unseen attacks of the same threat model (DNN-crafted, non-adaptive). The choice of the robust anchor matters little: with the FGSM-only anchor, PGD accuracy changes by at most 1.6 points (MNIST 42.1, SVHN 19.7, GTSRB 12.6) at similar clean accuracy (98.0, 88.6, 88.9).

\begin{table*}[t]
\centering
\footnotesize
\setlength{\tabcolsep}{3pt}
\resizebox{\textwidth}{!}{%
\begin{tabular}{lccccccccc}
\toprule
 & \multicolumn{3}{c}{MNIST} & \multicolumn{3}{c}{SVHN} & \multicolumn{3}{c}{GTSRB} \\
\cmidrule(lr){2-4}\cmidrule(lr){5-7}\cmidrule(lr){8-10}
Method & $\Delta$Clean & $\Delta$PGD & $\Delta$AA & $\Delta$Clean & $\Delta$PGD & $\Delta$AA & $\Delta$Clean & $\Delta$PGD & $\Delta$AA \\
\midrule
Hand-set case1 & $-$0.6 $\pm$ 0.1 & 33.6 $\pm$ 3.0 & 33.1 $\pm$ 3.1 & $-$1.2 $\pm$ 0.3 & 8.1 $\pm$ 0.7 & 7.5 $\pm$ 1.0 & $-$1.1 $\pm$ 0.3 & 3.1 $\pm$ 0.5 & 3.2 $\pm$ 1.2 \\
Hand-set case2 & $-$0.6 $\pm$ 0.1 & 33.4 $\pm$ 2.5 & 32.6 $\pm$ 2.9 & $-$1.8 $\pm$ 0.3 & 12.0 $\pm$ 0.7 & 11.0 $\pm$ 0.8 & $-$1.7 $\pm$ 0.3 & 5.0 $\pm$ 0.9 & 5.1 $\pm$ 1.4 \\
\midrule
Gated $(T,b)$  & $-$0.9 $\pm$ 0.2 & 34.8 $\pm$ 3.0 & 34.7 $\pm$ 3.9 & $-$0.9 $\pm$ 0.2 & 11.7 $\pm$ 1.8 & 10.9 $\pm$ 1.5 & $-$0.9 $\pm$ 0.3 & 4.0 $\pm$ 0.8 & 4.3 $\pm$ 1.2 \\
w-net          & $-$0.8 $\pm$ 0.4 & 35.5 $\pm$ 9.2 & 34.7 $\pm$ 9.9 & $-$0.5 $\pm$ 0.5 & 8.6 $\pm$ 4.2 & 8.1 $\pm$ 4.0 & $-$0.9 $\pm$ 0.7 & 5.6 $\pm$ 1.7 & 6.7 $\pm$ 1.4 \\
\textbf{w-interp $(T,b)$} & $-$0.8 $\pm$ 0.2 & 32.3 $\pm$ 6.1 & 31.9 $\pm$ 6.2 & $-$1.0 $\pm$ 0.3 & 11.3 $\pm$ 1.7 & 10.3 $\pm$ 1.1 & $-$1.1 $\pm$ 0.4 & 4.9 $\pm$ 1.3 & 5.2 $\pm$ 0.8 \\
\bottomrule
\end{tabular}}
\caption{Accuracy difference to equal-weight DkNN in points, paired per seed (mean $\pm$ std over 5 seeds). AA: DNN-crafted AutoAttack transferred to DkNN. The first two rows are non-adaptive hand-set static weights; the rest are adaptive variants with the equal $\rightarrow$ clean+FGSM anchors.}
\label{tab:paired}
\end{table*}

\paragraph{Why the calibrated gate.} Plain interpolation with $g=\sigma(s)$ is a different trade-off point, not a better one: with the clean+FGSM anchor it reaches 96.7\% clean and 60.3\% PGD on MNIST, and 86.0\% and 26.6\% on SVHN, so it loses 2.1 and 3.5 clean points. The $(T,b)$ selection is what enforces the clean-accuracy budget, giving up part of the robust gain to keep clean accuracy within about one point of equal weights (see ``What the budget does and does not guarantee'' above). On GTSRB the plain gate happens to land at the same point (88.6\%, 12.9\%).

\paragraph{Comparison with static weights.} We compare adaptive and static weighting at matched clean accuracy in two ways, both by linear interpolation of seed-averaged curves (which may underestimate a concave frontier).

\emph{Learned static frontier.} We interpolate the $\lambda$-sweep at the clean accuracy of w-interp $(T,b)$. On SVHN, w-interp is about 3.8 PGD points above the frontier (19.7 versus 15.9; AutoAttack 19.2 versus 15.9), and on GTSRB about 1.9 points above (13.2 versus 11.3; AutoAttack 12.8 versus 10.5). On MNIST it is about 2.5 points below it (40.5 versus 43.0; AutoAttack 39.0 versus 41.6), within the seed variability of 4.3.

\emph{Hand-set weights.} The hand-set weights are a stronger static baseline than the learned sweep. Interpolating the sweep at the clean accuracy of case1 (MNIST) and case2 (SVHN, GTSRB) gives roughly 37.5, 20.1 and 12.2 PGD points, against 41.8, 20.3 and 13.3 for the hand-set weights themselves, so these lie on or above the learned static frontier on all three datasets. Compared directly, w-interp is on par with the hand-set weights and does not beat them (Tables~\ref{tab:main} and~\ref{tab:paired}): on MNIST case1 has the higher PGD and AutoAttack accuracy (41.8 and 40.1 versus 40.5 and 39.0) at higher clean accuracy (98.3 versus 98.1); on SVHN and GTSRB w-interp keeps 0.7 and 0.6 more clean points than case2, and loses 0.6 PGD and 0.6 AutoAttack points on SVHN, and is within 0.1 PGD points and 0.2 AutoAttack points on GTSRB (13.2 versus 13.3 and 12.8 versus 12.6). All of these differences are within the seed std (0.5--2.8 for the hand-set weights, 1.4--4.3 for w-interp).

We therefore draw a modest conclusion. Hand-set shallow-layer weights, which follow directly from the layer ablation, already capture most of what input-adaptive weighting achieves in our setting. Adaptive weighting gives a small, suggestive gain over the \emph{learned} static frontier on the two color datasets, and no demonstrated gain over the hand-set weights. The differences are of the order of the seed std, so we regard them as suggestive in either direction. What w-interp adds is that the operating point is chosen automatically under an explicit budget, without hand-picking the weights, and that its OOD behavior is slightly closer to equal weights than that of the hand-set weights (largest paired AUROC change 0.005 versus 0.012).

\paragraph{Comparison with other adaptive variants.} The three adaptive variants reach similar accuracy (Tables~\ref{tab:main} and~\ref{tab:paired}), and w-interp is not the most robust on every dataset. Its advantages are elsewhere. Against gated $(T,b)$, it is equally accurate but satisfies Proposition~\ref{prop:valid} and preserves OOD detection better. Against w-net, it has no network to train and has lower variance: the paired std of the PGD gain on MNIST is 6.1 versus 9.2, and on SVHN 1.7 versus 4.2.

\paragraph{Gap to the oracle.} All adaptive methods remain far from the oracle gate (for example 40.5\% versus 68.8\% PGD on MNIST, 19.7\% versus 45.5\% on SVHN; AutoAttack 39.0\% versus 68.3\% and 19.2\% versus 44.0\%), so the limiting factor appears to be the gate's ability to identify adversarial inputs and not the interpolation. We infer this from the oracle gap and did not measure the separation of gate values between clean and attacked inputs directly (see Section~\ref{sec:limits}).

\subsection{Out-of-distribution detection and credibility}
\label{sec:ood}
Table~\ref{tab:ood} shows that credibility separates OOD from in-distribution data better than softmax confidence on three of four OOD sets (AUROC, credibility versus softmax): notMNIST 0.974 versus 0.949, CIFAR-10 0.905 versus 0.846, rotated SVHN 0.918 versus 0.827. On rotated MNIST it is worse (0.879 versus 0.901).

\begin{table*}[t]
\centering
\small
\setlength{\tabcolsep}{3pt}
\begin{tabular}{llccccccc}
\toprule
Model & OOD set & Softmax & Equal & Hand-set case2 & Static FGSM-only & Gated $(T,b)$ & w-interp $(T,b)$ & w-net \\
\midrule
MNIST & notMNIST     & 0.949 & 0.974 & 0.974 & 0.952 & 0.961 & 0.973 & 0.975 \\
MNIST & Rotated 45$^\circ$ & 0.901 & 0.879 & 0.873 & 0.847 & 0.865 & 0.875 & 0.877 \\
SVHN  & CIFAR-10     & 0.846 & 0.905 & 0.897 & 0.818 & 0.899 & 0.904 & 0.905 \\
SVHN  & Rotated 45$^\circ$ & 0.827 & 0.918 & 0.930 & 0.897 & 0.921 & 0.923 & 0.919 \\
\bottomrule
\end{tabular}
\caption{OOD detection AUROC (mean of 5 seeds; std $\le 0.022$). Softmax: DNN confidence; other columns: DkNN credibility under each layer weighting. Adaptive variants use the equal $\rightarrow$ clean+FGSM anchors.}
\label{tab:ood}
\end{table*}

Weighting that favors shallow layers costs some OOD performance: FGSM-only static weights lower the SVHN-versus-CIFAR-10 AUROC from 0.905 to 0.818 and the MNIST-versus-notMNIST AUROC from 0.974 to 0.952. w-interp $(T,b)$ largely avoids this: relative to equal weights, its paired AUROC change is at most 0.005 in magnitude (MNIST: $-0.001$ notMNIST, $-0.003$ rotated; SVHN: $-0.002$ CIFAR-10, $+0.005$ rotated). The hand-set weights (case2) are close behind (paired changes of at most 0.012 in magnitude, the largest being an increase on rotated SVHN). Gated $(T,b)$ loses more on MNIST (notMNIST 0.961 versus 0.973 for w-interp) and on SVHN (CIFAR-10 0.899 versus 0.904). A possible reason is that p-value mixing combines two scores with different scales, whereas w-interp keeps a single nonconformity measure; we did not test this explanation directly.

Credibility is a conformal p-value, and p-values for exchangeable data are roughly uniform, so mean credibility on clean data is about 0.5--0.6 even at 99\% accuracy. The resulting ECE of 0.36--0.40 is a consequence of this design and is essentially unchanged by weighting (Table~\ref{tab:cred}, Appendix~\ref{app:cred}); credibility should be used as a threshold or ranking statistic and not as a probability of correctness. Under attack, wrongly classified adversarial inputs receive low credibility (0.06 on MNIST, 0.34--0.36 on SVHN and GTSRB for equal weights under PGD). Weighting raises this on MNIST (0.062 to 0.080 with case1), meaning the remaining errors are somewhat harder to flag, and leaves it essentially unchanged on SVHN and GTSRB.

\section{Limitations}
\label{sec:limits}
\paragraph{Non-adaptive attacks.} All attacks are crafted on the DNN and transferred to DkNN; none targets the neighbor-retrieval layers or the gate. An attacker aware of the layer weights could perturb shallow representations directly, and shallow-layer robustness may then disappear~\cite{sitawarin2019dknn,tramer2020adaptive}. The gate adds a second target: an attacker who pushes the gate features toward clean-looking values would receive $w(x)\approx w^{\mathrm{eq}}$, and w-interp would fall back to the equal-weight DkNN, which retains only 7--9\% under strong attacks. Our results should be read as showing where \emph{non-adaptive} robustness lives and how to use it cheaply, not as a certified or adaptive-robust defense. Evaluating adaptive attacks against layer-weighted DkNN, including the attack of \citet{sitawarin2019dknn}, is the most important next step.

\paragraph{Budget is enforced on the tune set.} The one-point clean-accuracy budget constrains out-of-fold accuracy on the tune set. The evaluation-set drop can deviate from it (we observe 0.8--1.1 points; the GTSRB mean of 1.1 slightly exceeds the nominal budget), and individual seeds may exceed it by more.

\paragraph{Weights and gate are fit at the test attack budget.} The FGSM images used to fit anchors, gates and $(T,b)$ (crafted on the tune images) use the same $\epsilon$ as the FGSM evaluation; we did not test other budgets or threat models.

\paragraph{Gate not analyzed directly.} We do not report how the gate values are distributed on clean versus attacked inputs. That the gate adapts, and that it transfers from FGSM to BIM, PGD and AutoAttack, is therefore supported only indirectly, by the accuracy gains over equal weights and by the gap to the oracle gate, which shows that the gate is far from perfect.

\paragraph{Static baselines.} Hand-set weights follow from the layer ablation, and the fixed $\lambda$ of the learned static baseline was picked after seeing results. The comparison between adaptive and static weighting is therefore approximate, and differences of 2--4 points are of the order of the seed std.

\paragraph{Scope.} Three datasets, small CNNs, and five seeds. The trade-off is steeper on SVHN and GTSRB, where shallow layers alone lose much clean accuracy, so gains there are smaller. The CW result at $\kappa{=}0$ should not be interpreted as robustness.

\paragraph{Safety implications.} Credibility can support a reject option, and layer weighting can raise robust accuracy at small clean cost, but credibility is not a probability of correctness and its value on errors depends on the attack and the weighting. The conformal guarantee of w-interp holds for exchangeable clean inputs and not under attack.

\section{Conclusion}
Equal layer weighting is unsuitable for DkNN. Equal-weight DkNN is not robust to strong attacks even when they are not adaptive, and equal weights are not a good compromise because the layers specialize: shallow layers carry robustness to DNN-crafted attacks (PGD and AutoAttack alike), deep layers carry clean accuracy, and equal weights dilute the former. This layer specialization is the main finding of the paper. Unequal weights can exploit it, and simple hand-set shallow-layer weights already do so. As a further way to exploit it, we introduced w-interp $(T,b)$, which interpolates layer weights per input with a gate whose threshold and sharpness are selected under a clean-accuracy budget. It keeps the conformal form of DkNN, costs about one clean point on the tune-set budget (0.8--1.1 on evaluation), raises PGD accuracy by 32, 11 and 5 points and AutoAttack accuracy by 32, 10 and 5 points on MNIST, SVHN and GTSRB, and largely preserves OOD detection. However, it is on par with hand-set static weights and improves only modestly on learned static weights on the color datasets. Evaluating against adaptive attacks that target the neighbor search and the gate, and building better adversarial-input gates (the gap to the oracle is large), are the main next steps.

\appendix
\section{Layer Ablation}
\label{app:ablation}
Table~\ref{tab:ablation} gives the numbers behind Figure~\ref{fig:ablation}, together with the leave-one-out (``drop'') variants. The standard deviation over 5 seeds is at most 1.5 points for clean accuracy and 3.4 points for PGD and AutoAttack accuracy. Attacked accuracies use 1{,}000 images per seed, and all attacks are DNN-crafted and transferred to DkNN.

\begin{table*}[tb]
\centering
\small
\setlength{\tabcolsep}{3pt}
\begin{tabular}{lccccccccc}
\toprule
 & \multicolumn{3}{c}{MNIST} & \multicolumn{3}{c}{SVHN} & \multicolumn{3}{c}{GTSRB} \\
\cmidrule(lr){2-4}\cmidrule(lr){5-7}\cmidrule(lr){8-10}
Layers used & Clean & PGD & AA & Clean & PGD & AA & Clean & PGD & AA \\
\midrule
All (equal)  & 98.8 & 8.2  & 7.0  & 89.5 & 8.3  & 8.9  & 89.8 & 8.3  & 7.5 \\
\midrule
Only conv1   & 94.7 & 69.7 & 69.2 & 57.5 & 44.5 & 44.3 & 44.2 & 27.0 & 24.6 \\
Only conv2   & 97.1 & 42.8 & 40.9 & 77.2 & 38.6 & 36.2 & 67.9 & 22.9 & 21.7 \\
Only conv3   & 98.9 & 0.4  & 0.6  & 87.1 & 8.5  & 10.1 & 87.1 & 9.1  & 8.2 \\
Only fc200   & --   & --   & --   & --   & --   & --   & 89.4 & 5.3  & 4.1 \\
Only logits  & 98.8 & 0.2  & 0.3  & 88.4 & 0.7  & 2.3  & 87.4 & 5.6  & 4.1 \\
\midrule
Drop conv1   & 98.9 & 0.7  & 0.6  & 89.6 & 6.1  & 7.2  & 89.9 & 7.2  & 6.4 \\
Drop conv2   & 98.9 & 0.7  & 0.5  & 89.6 & 4.3  & 5.9  & 89.9 & 6.7  & 6.0 \\
Drop conv3   & 98.4 & 34.0 & 31.9 & 88.7 & 11.6 & 12.1 & 89.4 & 8.2  & 7.3 \\
Drop fc200   & --   & --   & --   & --   & --   & --   & 88.6 & 10.5 & 9.9 \\
Drop logits  & 98.5 & 34.1 & 32.0 & 86.2 & 20.4 & 19.7 & 89.0 & 10.1 & 9.7 \\
\bottomrule
\end{tabular}
\caption{Layer ablation: clean, PGD and AA accuracy (\%) of DkNN with equal weights over the layers used; mean of 5 seeds. AA: DNN-crafted AutoAttack transferred to DkNN.}
\label{tab:ablation}
\end{table*}

\section{Static \texorpdfstring{$\lambda$}{lambda}-Sweep}
\label{app:sweep}
Table~\ref{tab:sweep} reports static learned weights for the loss $\mathrm{CE}_{\mathrm{clean}}+\lambda\,\mathrm{CE}_{\mathrm{FGSM}}$, from clean-only weights ($\lambda{=}0$) to FGSM-only weights ($\lambda{=}\infty$). The trade-off is steepest on GTSRB. The standard deviation over 5 seeds is at most 3.3 points for clean accuracy and 4.4 points for PGD and AutoAttack accuracy. Table~\ref{tab:sweepauroc} gives the corresponding OOD detection AUROC.

\begin{table*}[tb]
\centering
\small
\setlength{\tabcolsep}{3pt}
\begin{tabular}{lccccccccc}
\toprule
 & \multicolumn{3}{c}{MNIST} & \multicolumn{3}{c}{SVHN} & \multicolumn{3}{c}{GTSRB} \\
\cmidrule(lr){2-4}\cmidrule(lr){5-7}\cmidrule(lr){8-10}
$\lambda$ & Clean & PGD & AA & Clean & PGD & AA & Clean & PGD & AA \\
\midrule
0        & 98.9 & 1.5  & 1.1  & 89.6 & 5.3  & 6.5  & 89.9 & 7.8  & 6.9 \\
0.03     & 98.6 & 29.4 & 27.6 & 89.6 & 6.8  & 7.8  & 89.9 & 7.9  & 7.2 \\
0.1      & 97.9 & 48.4 & 47.2 & 89.2 & 11.0 & 11.7 & 89.7 & 8.6  & 7.7 \\
0.3      & 96.8 & 61.0 & 60.4 & 87.6 & 20.7 & 20.0 & 89.1 & 10.7 & 9.8 \\
1        & 95.8 & 66.3 & 65.7 & 81.8 & 35.5 & 33.9 & 86.1 & 15.3 & 15.1 \\
3        & 95.3 & 67.9 & 67.1 & 75.2 & 44.3 & 42.7 & 74.8 & 22.3 & 21.3 \\
10       & 95.1 & 68.4 & 67.9 & 74.0 & 45.0 & 43.8 & 61.8 & 26.8 & 25.2 \\
$\infty$ & 95.1 & 68.8 & 68.3 & 73.0 & 45.5 & 44.0 & 58.9 & 27.5 & 25.5 \\
\bottomrule
\end{tabular}
\caption{Static learned weights: clean, PGD and AA accuracy (\%) as a function of $\lambda$; mean of 5 seeds. AA: DNN-crafted AutoAttack transferred to DkNN.}
\label{tab:sweep}
\end{table*}

\begin{table}[tb]
\centering
\small
\setlength{\tabcolsep}{4pt}
\begin{tabular}{lcc}
\toprule
$\lambda$ & MNIST (notMNIST) & SVHN (CIFAR-10) \\
\midrule
0        & 0.974 & 0.904 \\
0.03     & 0.974 & 0.905 \\
0.1      & 0.973 & 0.904 \\
0.3      & 0.968 & 0.897 \\
1        & 0.961 & 0.866 \\
3        & 0.957 & 0.830 \\
10       & 0.954 & 0.823 \\
$\infty$ & 0.952 & 0.818 \\
\bottomrule
\end{tabular}
\caption{OOD detection AUROC of static learned weights as a function of $\lambda$; mean of 5 seeds.}
\label{tab:sweepauroc}
\end{table}

\section{Credibility Statistics}
\label{app:cred}
Table~\ref{tab:cred} lists the mean credibility on clean inputs, the ECE of credibility, and the mean credibility of misclassified PGD inputs (CredWrong). The standard deviation of CredWrong over 5 seeds is at most 0.039.

\begin{table}[tb]
\centering
\small
\setlength{\tabcolsep}{3pt}
\begin{tabular}{llccc}
\toprule
Data & Weights & Mean cred. & ECE & CredWrong \\
\midrule
MNIST & Equal & 0.592 & 0.396 & 0.062 \\
      & case1 & 0.589 & 0.393 & 0.080 \\
      & case2 & 0.589 & 0.393 & 0.081 \\
\addlinespace[3pt]
SVHN  & Equal & 0.518 & 0.377 & 0.358 \\
      & case1 & 0.519 & 0.363 & 0.352 \\
      & case2 & 0.520 & 0.356 & 0.347 \\
\addlinespace[3pt]
GTSRB & Equal & 0.515 & 0.383 & 0.340 \\
      & case1 & 0.517 & 0.371 & 0.342 \\
      & case2 & 0.517 & 0.364 & 0.350 \\
\bottomrule
\end{tabular}
\caption{Credibility statistics on clean and PGD inputs (DNN-crafted PGD transferred to DkNN); mean of 5 seeds.}
\label{tab:cred}
\end{table}

\FloatBarrier
\bibliography{refs}

\end{document}